\documentclass[letterpaper,10pt,conference]{ieeeconf}
\usepackage{amsmath,amssymb,booktabs,graphicx,tabularx,array,url,cite}
\usepackage{float,color}
\usepackage{capt-of}
\graphicspath{{./}{paper_revision_20260910/}}
\newcolumntype{Y}{>{\raggedright\arraybackslash}X}

\makeatletter
\providecommand{\bstctlcite}[1]{\@bsphack
  \@for\@citeb:=#1\do{%
    \edef\@citeb{\expandafter\@firstofone\@citeb}%
    \if@filesw\immediate\write\@auxout{\string\citation{\@citeb}}\fi}%
  \@esphack}
\makeatother

\IEEEoverridecommandlockouts
\title{Aligning Arm-Guided Prosthetic Hands with Latent Human Intent through Uncertainty-Aware Semantic Reasoning}
\author{Anonymous Authors}

\newif\ifanonymous

\ifanonymous
\author{
Anonymous Authors%
}
\else
  \author{%
    Zhaoda Du$^{1}$,
    Michael Bowman$^{2}$,
    and Xiaoli Zhang$^{1}$%
    \thanks{$^{1}$Colorado School of Mines; $^{2}$University of Pennsylvania.}%
    \thanks{Corresponding author: Xiaoli Zhang (xlzhang@mines.edu).}%
}
\fi

\begin{document}
\bstctlcite{IEEEBSTcontrol}
\maketitle
\raggedbottom

\ifanonymous\else
  \AddToHookNext{shipout/foreground}{%
    \put(0,\dimexpr-\paperheight+0.43in\relax){%
      \makebox[\paperwidth][c]{\normalfont\sffamily\fontsize{8}{9}\selectfont
        \shortstack[c]{This work has been submitted to the IEEE for possible publication.\\
          Copyright may be transferred without notice, after which this version may no longer be accessible.}}}%
  }
\fi

\begin{abstract}
Vision-based semi-autonomous prosthetic hands aim to reduce the user’s control burden by managing grasp and release while the user guides the arm. However, existing controllers rely on proximity cues or learned motion patterns that may not capture the semantic context of the interaction, leading to wrong decisions misaligned with the user’s intent in various tasks of real world. Precise manipulation alignment requires the prosthetic hand to make decisions using both task semantics and the user’s arm motion. Vision-language models (VLMs) offer semantic understanding of human–object interactions, but translating this understanding into reliable hand-state transitions remains underexplored. We propose a semantic- and uncertainty-aware framework for arm-guided prosthetic control that infers the user's intent from egocentric visual history. The framework stabilizes VLM predictions through Uncertainty-aware Temporal Regularization. A separate VLM serves as an external uncertainty estimator: it assesses whether the learned temporal prior applies to the ongoing human--object interaction, and its output determines the strength of regularization. Under high uncertainty, the framework also triggers a Context-Aware Release Safety Filter to assess whether the hand can open without causing an unintended drop. We compared five control methods in 900 trials across six manipulation tasks. On seen tasks, task-averaged first-attempt success was 91.4\% for our framework, 56.1\% for the imitation learning baseline, and 74.2\% for Pure VLM. On unseen tasks, the corresponding rates were 84.6\%, 2.6\%, and 50.0\%.
\end{abstract}

\section{Introduction}
\label{sec:introduction}

\begin{figure}[t]
    \centering
    \includegraphics[width=\linewidth]{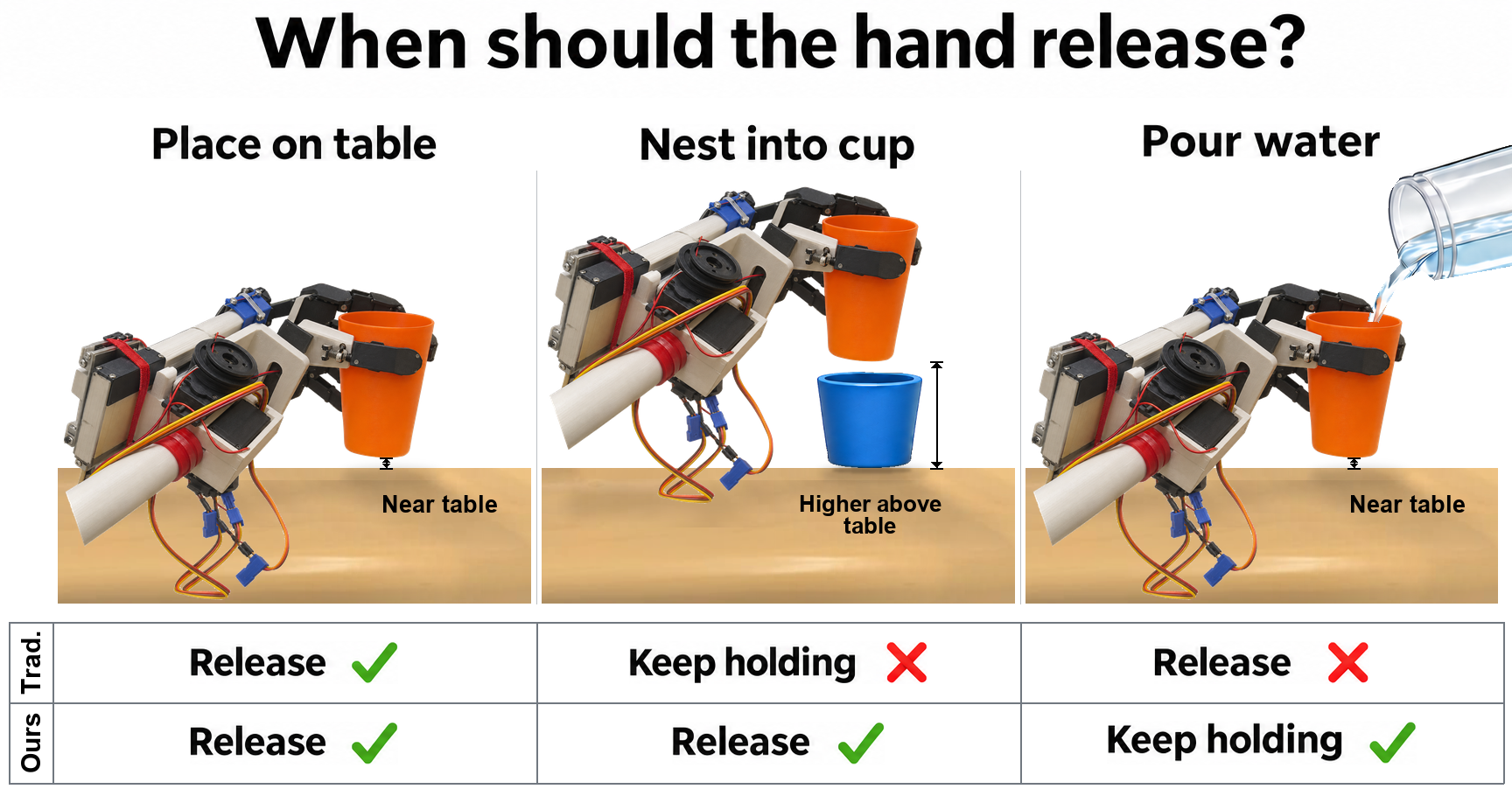}
    \caption{Context-dependent release intent in arm-guided underactuated prosthetic hand control. A proximity-based rule controller cannot reliably determine when to release: release is appropriate for table placement and cup nesting, whereas the receiving cup should remain grasped during pouring. Checkmarks and crosses indicate appropriate and inappropriate decisions in this conceptual comparison.}
    \label{fig:motivation}
\end{figure}

Semi-autonomous prosthetic hands can support everyday activities by offloading part of the user’s control burden. Despite substantial progress in prosthetic control via vision~\cite{zandigohar2024fusion}, abandonment of powered upper-limb prosthetic devices remains common, with reported rates of approximately 23\% in adults and 35\% in children~\cite{arm-abandonment}. A fundamental challenge in semi-autonomous prosthetic hand control is determining when the user intends to grasp or release an object~\cite{shi2025biosignals,zaman2026voluntary}. Recognizing the object alone is not enough to make the correct grasp-release decision since the same object can serve different purposes across tasks~\cite{Kwon_2021_ICCV,du2026printability}. Fig.~\ref{fig:motivation} shows, a cup should be released near the tabletop during placement or above another cup during nesting, but a receiving cup held near the same tabletop must remain grasped during pouring. Aligned and precise everyday manipulation therefore requires the prosthetic hand to use both the semantic context of the objects involved and the motion of the user's arm to infer when the user intends to grasp, hold, or release an object.

In arm-guided manipulation, the user directly guides the prosthetic hand's position and orientation, while the controller determines its grasp configuration. Existing vision-based controllers use proximity cues or learned visuomotor policies to support grasping and releasing~\cite{xu2025vision,shi2025biosignals}. Similar spatial configurations can arise for different intended actions, and associations learned from demonstrations may not transfer to changed manipulation requirements.

Vision-language models (VLMs) offer semantic understanding for interpreting objects and interaction contexts~\cite{zitkovich2023rt2,sulaiman2026perfinger}. However, semantic understanding alone does not establish when the user intends to grasp, maintain, or release. In this study, we identify three challenges in translating these capabilities into intent-aligned grasp-and-release control:
\begin{itemize}
    \item \textbf{Temporal consistency:} Predictions may fluctuate between maintaining a grasp and initiating release.
    \item \textbf{Uncertainty in unfamiliar interactions:} Learned temporal patterns may no longer be applicable, even when action predictions remain confident.
    \item \textbf{Training-specific timing bias:} A fine-tuned VLM may overfit to the grasp-release timing patterns in training demonstrations, causing wrong release when unfamiliar tasks require longer holding.
\end{itemize}

To address these challenges, we propose a semantic and uncertainty-aware framework for arm-guided prosthetic hand control. The framework uses a fine-tuned VLM to anticipate the user’s grasp and release intent from an egocentric view. A separate VLM guides uncertainty-aware temporal regularization by assessing how well learned timing patterns apply to the current human–object interaction. Under high uncertainty, a grasp-to-release request triggers the Context-Aware Release Safety Filter to assess the risk of an unintended drop.

\noindent The main contributions are:
\begin{itemize}
    \item \textbf{Semantic–temporal intent inference.} We use a fine-tuned VLM to infer grasp and release intent from egocentric visual observations and a continuous-time hidden Markov model prior to stabilize these predictions over time, reducing wrong switches between holding and releasing.
    \item \textbf{Uncertainty-aware temporal regularization.} We introduce an external VLM-based estimator of uncertainty about whether learned grasp–release timing applies to the current human–object interaction. The greater this uncertainty, the less the controller relies on the temporal prior when predicting the user’s hand-control intent.
    \item \textbf{Context-aware release safety filtering.} We introduce a release filter that activates only when uncertainty is high and the controller requests a transition from grasp to release. It checks whether opening the hand could cause an unintended drop and maintains the grasp if release is judged unsafe. 
\end{itemize}
\section{Related Work}
\label{sec:related_work}

\subsection{Vision-Based Prosthetic Hand Control}
\label{subsec:vision_prosthetics}
Compared with EMG-only control~\cite{boyd2026probabilistic}, vision-based approaches incorporate object and environmental context, potentially reducing the user input required for grasp selection and execution. Early work used stereovision to select grasp type and size, while deep-learning approaches classified objects according to suitable grasp patterns~\cite{markovic2014stereovision,ghazaei2017vision}. Subsequent systems supported continuous depth-based hand preshaping and multimodal grasp assistance, while retaining user supervision over execution~\cite{castro2022continuous,starke2022semi}.

More recently, Xu \emph{et al.} mapped hand--object distance to finger configurations and inferred target objects from wrist trajectories~\cite{xu2025vision}. Shi \emph{et al.} use imitation learning that learned camera-based grasp-and-release control from demonstrations, with release performed by bringing the held object close to the tabletop~\cite{shi2025biosignals}. VLMs can predict how to grasp an object~\cite{karaali2025bionic} or trigger grasp planning upon target recognition~\cite{sulaiman2026perfinger}. These approaches demonstrate effective geometric reasoning and learned visuomotor coordination. However, selecting a suitable grasp or reproducing demonstrated behavior does not by itself establish when release is appropriate in an unfamiliar interaction. Similar spatial configurations may require release or continued holding depending on the ongoing task. Our framework incorporates VLM-based semantic reasoning to infer latent grasp-and-release intent beyond geometric proximity and familiar visuomotor patterns.

\subsection{VLM for Robotic Manipulation}
\label{subsec:semantic_alignment}
VLMs have enabled robotic manipulation through multimodal reasoning, planning, and action generation. PaLM-E integrates visual observations and language for embodied reasoning and manipulation planning~\cite{driess2023palme}. ReKep uses GPT-4o to generate relational keypoint constraints that are converted into robot motions through optimization~\cite{huang2025rekep}. Ye \emph{et al.}~\cite{ye2026reins} evaluated GPT-6.1 Sol, GPT-6 Astra, and Claude Opus 5.5 on a physical dual-arm robot, with each model controlling the robot through 3D perception tools and action primitives. VLA models such as RT-2 and OpenVLA learn visuomotor policies connecting observations and language instructions to robot actions~\cite{zitkovich2023rt2,kim2025openvla}. VLM semantic intent inference has also supported shared-control arbitration~\cite{du2026capability}.

\textbf{Arm-guided prosthetic manipulation is inherently a shared control manipulation task: the user determines arm motion, while the controller determines grasp-and-release transitions.} Unlike autonomous manipulation, these actions are not coordinated by a single policy. For VLA policies that predict action chunks, executing these chunks without reassessing the evolving interaction may misalign hand transitions with the user's actual movement, particularly when movement differ from training demonstrations. This motivates repeatedly estimating the desired near-future hand state from updated observations rather than committing to a predefined action sequence. We use a VLM for semantic intent anticipation, complemented by uncertainty-aware temporal regularization and Context-Aware Release Safety Filter to support consistent and appropriate transitions.

\subsection{Uncertainty-Aware Vision-Language Models}
\label{subsec:vlm_uncertainty}
Prior work has examined how reliably model outputs reflect prediction uncertainty. Guo \emph{et al.}~\cite{guo2017calibration} studied post-hoc calibration through temperature scaling; subsequent VLM studies examined calibration under distribution and label-set shifts~\cite{tu2024vlmcalibration} and after prompt tuning~\cite{wang2025vlmcalibration}. For action prediction, researchers have estimated uncertainty from action-token probabilities~\cite{karli2025ask}, as well as from self-reported confidence and agreement across repeated predictions~\cite{du2026decision}. In robot planning, KnowNo~\cite{ren2023knowno} uses conformal prediction to determine when a robot should ask for help.

Uncertainty estimates derived from a VLM's own outputs can be unreliable; the model may consistently favor release even when the task requires continued holding. This work explores using a separate VLM to assess uncertainty about whether learned grasp-release timing applies to the current interaction. The external estimator compares each observed interaction against the same predefined training-task descriptions rather than relying on the action model's self-assessment. A weaker match reduces reliance on the learned temporal prior.

\begin{figure*}[!t]
    \centering
    \includegraphics[width=\linewidth]{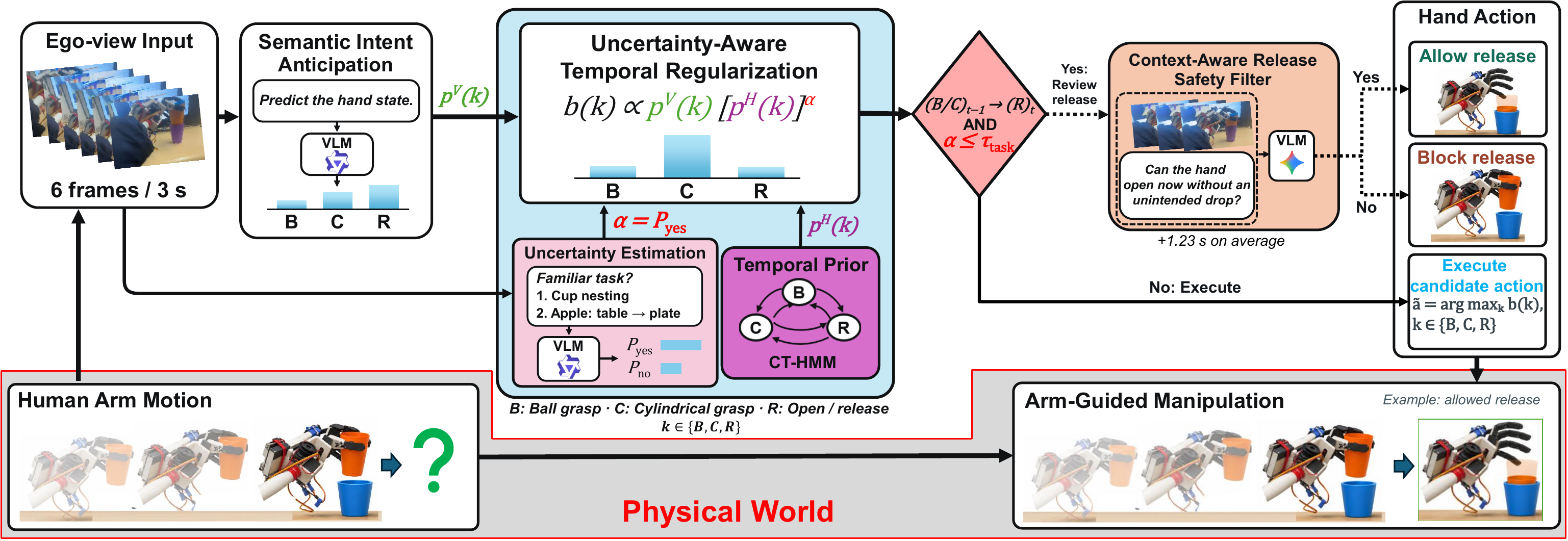}
    \caption{Overview of the arm-guided prosthetic hand control framework. The user guides the arm, while \textbf{Semantic Intent Anticipation} uses a fine-tuned Qwen3-VL-4B to predict the intended hand state from egocentric visual history and the latest issued hand command. The \textbf{Uncertainty Estimator} uses a separate, frozen Qwen3-VL-4B to estimate the task-match probability, $\alpha=P_{\mathrm{yes}}$. The \textbf{Temporal Prior} is provided by a CT-HMM. \textbf{Uncertainty-Aware Temporal Regularization} weights this prior by $\alpha$; a lower weight reflects greater uncertainty about whether the prior applies. The \textbf{Context-Aware Release Safety Filter} (Gemini Robotics ER~2 Preview) activates only when uncertainty is high and the controller requests a grasp-to-release transition. It allows release or maintains the current grasp based on the risk of an unintended drop.}
    \label{fig:framework_overview}
\end{figure*}

\section{Methods}
\label{sec:methods}

\subsection{Framework Overview}

We formulate arm-guided prosthetic hand control as inference of latent hand-control intent, defined as the user's desired grasp or release state during ongoing manipulation. This intent is inferred from egocentric visual observations to guide hand-state transitions and we apply the control on an underactuated 3 motor prosthetic hand. As shown in Fig.~\ref{fig:framework_overview}, the framework comprises of three modules: 1) semantic intent anticipation, 2) uncertainty-aware temporal regularization, and 3) context-aware release safety filtering. All of which are covered in the following sections.

\subsection{Semantic Intent Anticipation}
\label{sec:observations}
\label{sec:semantic_prediction}

We fine-tune a vision-language model (VLM) on prosthetic manipulation demonstrations to anticipate the user's intended hand state. The input $O=(I,a)$ comprises six egocentric frames $I$ sampled from up to 3~seconds of recent visual history and the latest successfully issued hand command $a$.

Given $O$, the VLM outputs a next-token logit $z_{\mathrm{VLM}}(k)$ for each candidate state $k\in\mathcal{K}=\{B,C,R\}$, where $B$, $C$, and $R$ denote ball grasp, cylindrical grasp, and opening/release, respectively. The state set could be extended to other grasp types with corresponding training demonstrations. We apply temperature scaling~\cite{guo2017calibration} to obtain the calibrated action probabilities:
\begin{equation}
 p^{V}(k)=
 \frac{\exp\!\left(z_{\mathrm{VLM}}(k)/T\right)}
 {\sum_{j\in\mathcal{K}}\exp\!\left(z_{\mathrm{VLM}}(j)/T\right)},
 \qquad k\in\mathcal{K},
 \label{eq:calibration}
\end{equation}

where $T>0$ is fitted on held-out calibration data.

\subsection{Uncertainty-Aware Temporal Regularization}
\subsubsection{Temporal Prior}
\label{sec:hmm_prediction}

\begin{figure}[!t]
    \centering
    \includegraphics[width=0.8\linewidth]{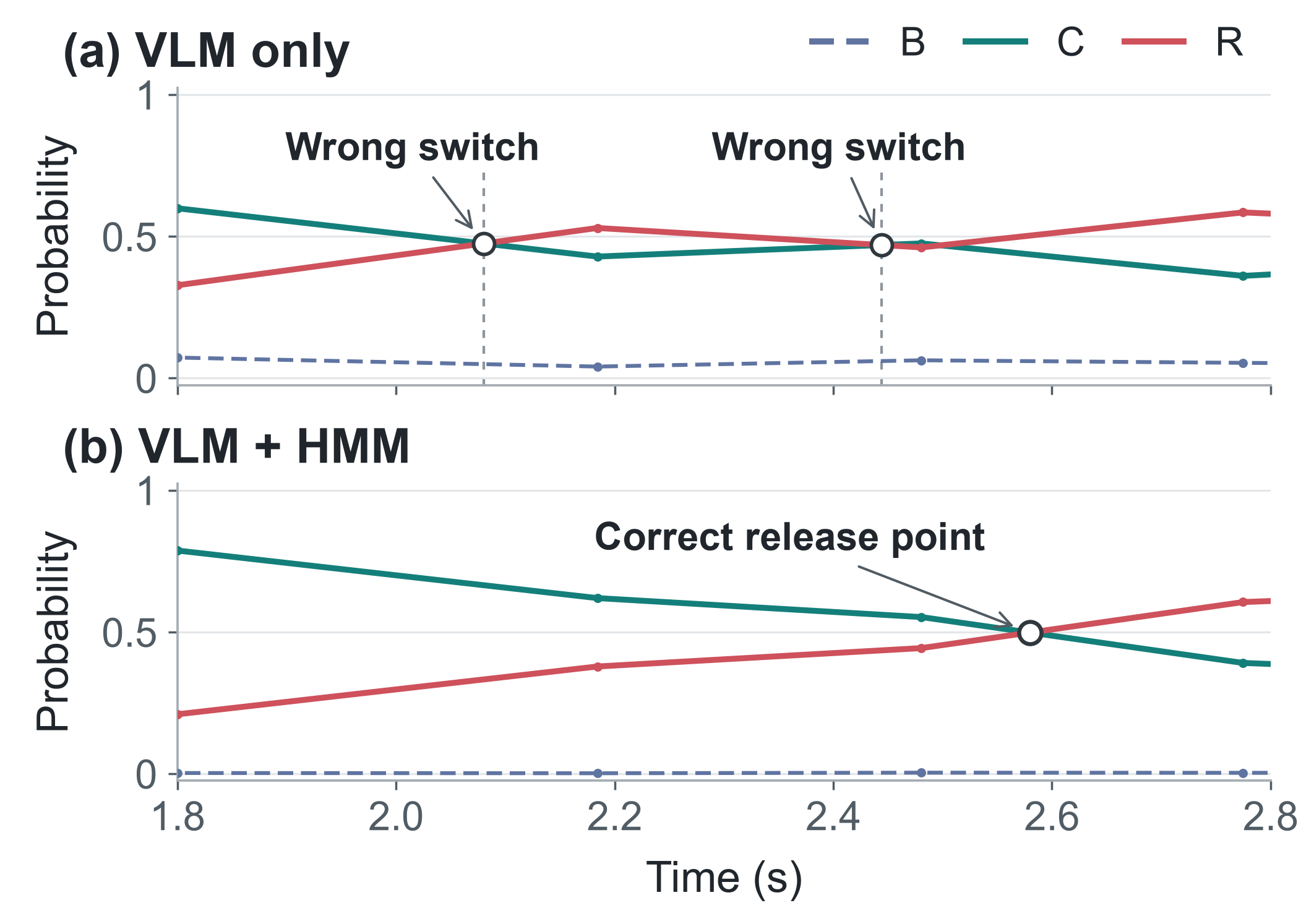}
    \caption{Effect of temporal regularization on release timing in a cup-nesting trial. (a) With the VLM alone, release (R) briefly overtakes cylindrical grasp (C) twice before the intended release. (b) With the temporal prior, C remains the most probable state until the intended release. B denotes ball grasp.}
    \label{fig:temporal_stabilization}
\end{figure}

Visual cues alone may not distinguish continued grasp from intended release. In the cup-nesting example in Fig.~\ref{fig:temporal_stabilization}(a), the VLM briefly favors release while the hand is still holding the cup. To reduce the fluctuations, we use a continuous-time hidden Markov model (CT-HMM)~\cite{rabiner1989hmm} to predict the hand state from the previous state distribution:
\begin{equation}
 \mathbf p^{H}
 =
 \mathbf b_{\mathrm{prev}}\exp\!\left(\mathbf Q\Delta t\right),
 \label{eq:temporal_prior}
\end{equation}
Here, $\mathbf b_{\mathrm{prev}}$ is the distribution computed by~\eqref{eq:fusion} at the previous inference step, and $\Delta t$ is the time elapsed since that step. The transition-rate matrix $\mathbf Q$ is estimated from training command sequences and held fixed during inference.

\begin{figure*}[!t]
    \centering
    \includegraphics[width=\linewidth]{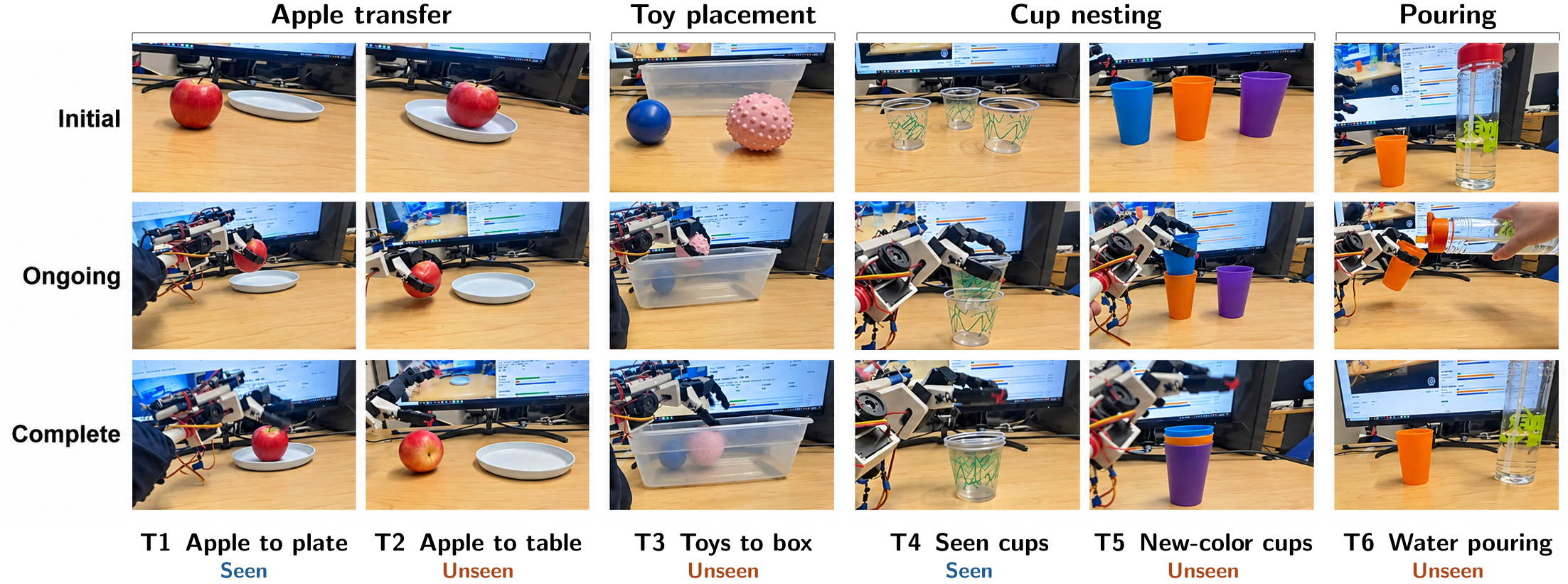}
    \caption{Representative egocentric views of the six manipulation tasks during evaluation. Rows show the initial, ongoing, and completed stages. \textit{Seen} conditions (T1, T4) were represented in the training demonstrations and evaluated in new trials; \textit{unseen} conditions (T2, T3, T5, T6) were evaluated only.}
    \label{fig:evaluation_tasks}
\end{figure*}

\subsubsection{Uncertainty Estimator}
\label{sec:intent}
\label{sec:task_match_judge}

Confidence in the current grasp does not establish whether the learned release timing applies. For example, both cup nesting and pouring involve a cylindrical grasp, but the cup must remain held during pouring.

A separate, frozen VLM therefore estimates task familiarity by answering yes or no: \textit{Does the observed human--object interaction match any of the training-task descriptions?} We normalize the two response logits and use $\alpha=P(\mathrm{yes})\in[0,1]$ as the temporal-prior weight. A lower $\alpha$ indicates greater uncertainty about whether the prior applies.

\subsubsection{Regularized Intent Inference}
\label{sec:fusion}

At each step, we update the calibrated VLM prediction $p^{V}$ from~\eqref{eq:calibration} using the temporal prior $p^{H}$ from~\eqref{eq:temporal_prior}, with $\alpha$ weighting only the prior:
\begin{equation}
 b(k)=
 \frac{p^{V}(k)\,[p^{H}(k)]^{\alpha}}
 {\displaystyle\sum_{j\in\mathcal K}p^{V}(j)\,[p^{H}(j)]^{\alpha}},
 \qquad \mathcal K=\{B,C,R\}.
 \label{eq:fusion}
\end{equation}

Selecting the most probable state is equivalent to minimizing a visual prediction cost and a weighted temporal penalty:
\begin{equation}
\begin{aligned}
 \tilde a
 &=\arg\max_{k\in\mathcal K} b(k)\\
 &=\arg\min_{k\in\mathcal K}\left[
 \underbrace{-\log p^V(k)}_{\text{visual prediction cost}}
 +\alpha\underbrace{\bigl[-\log p^H(k)\bigr]}_{\text{temporal prior penalty}}
 \right].
\end{aligned}
\end{equation}

As $\alpha$ decreases, the temporal penalty weakens; at $\alpha=0$, the VLM alone determines the candidate action. In Fig.~\ref{fig:temporal_stabilization}(b), temporal regularization keeps cylindrical grasp more probable than release until the intended release point.

\subsection{Context-Aware Release Safety Filtering}
\label{sec:control}

Although the fine-tuned VLM captures semantic context and anticipates state transitions, its predictions may be biased toward the timing and semantic patterns represented in the training demonstrations. Such biases may impair generalization to unfamiliar tasks and cause wrong release, potentially resulting in hazardous object drops. We introduce a context-aware release safety filter after temporal regularization.

A separate VLM checks whether releasing the object could cause an unintended drop. To limit the added latency, we invoke this filter only when the controller requests a switch from grasp ($B$ or $C$) to release ($R$) and the familiarity weight is at or below the threshold ($\alpha \leq \tau_{\mathrm{task}} = 0.95$). The model receives the latest three frames from $I$ and assesses whether opening the hand is appropriate in the current physical context. It returns a yes/no decision and a self-reported release-appropriateness score $c$.

\begin{figure}[!t]
\centering
\includegraphics[width=0.85\linewidth]{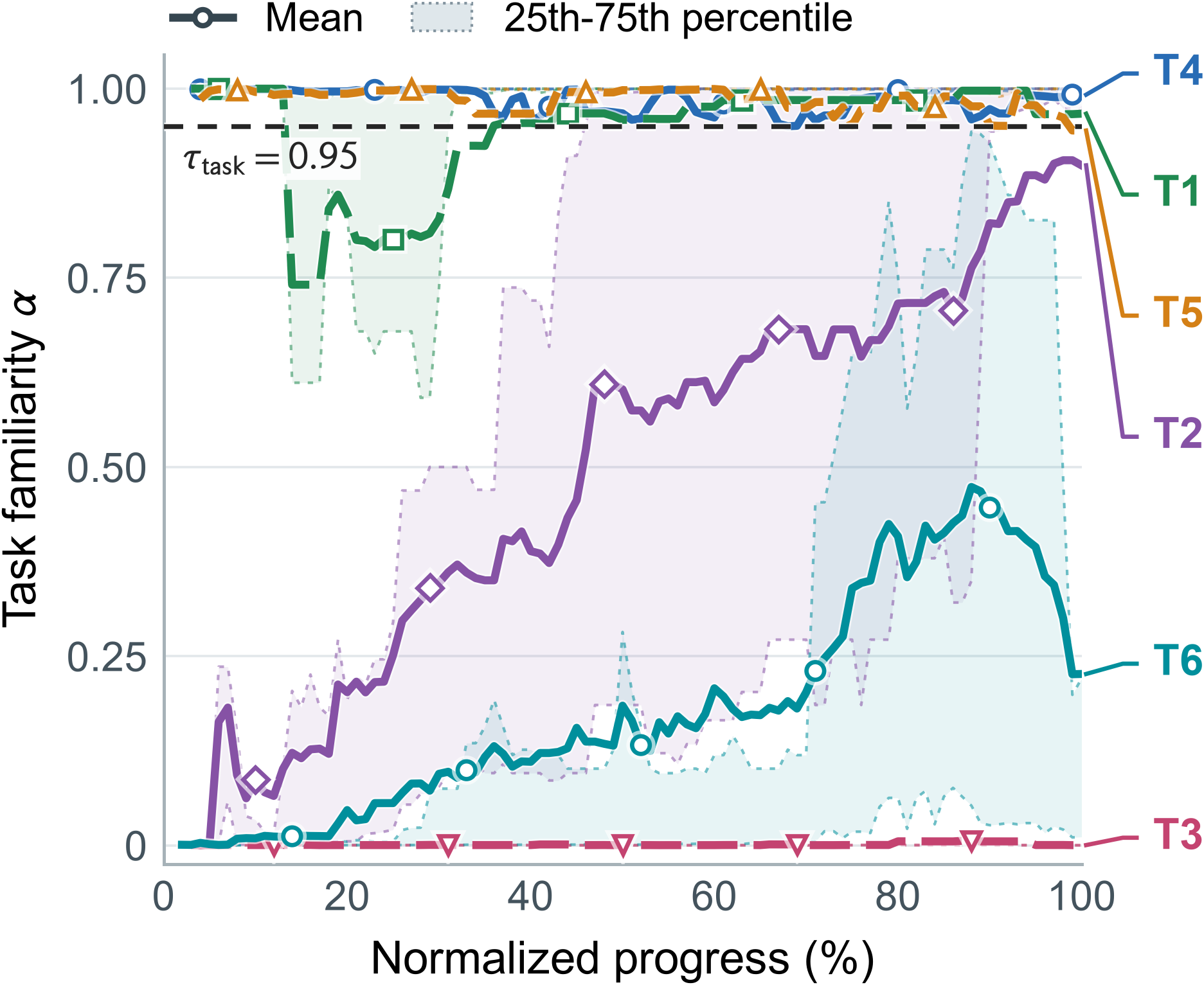}
\caption{Online task-familiarity weights across T1--T6 over normalized trial progress. Lines show trial-pooled means; shaded bands show the pointwise 25th--75th percentile, not confidence intervals. The dashed line marks the task-familiarity threshold for release safety filter ($\tau_{\mathrm{task}}=0.95$).}
\label{fig:task_familiarity_alpha}
\end{figure}

\section{Experimental Setup}
\label{sec:experimental_setup}

\subsection{Participants and Apparatus}
The institution’s Institutional Review Board (IRB) approved a set of experiments. Before participating in the study, written consent was obtained, acknowledging they understood the robot setup, the purpose of the study, and the potential risks involved. Six participants without motor impairments took part in the pilot study. The experimental design specified five trials per participant for each method and task, corresponding to $\approx 900$ trials. 

The experimental setup comprised an egocentric RGB camera and a tendon-driven prosthetic hand actuated by three motors. Participants held the prosthetic hand in their left hand and guided its position and orientation, while the controller selected the grasp or release configuration.

\subsection{Tasks and Objects}

\begin{figure}[!t]
    \centering
    \begingroup%
\setbox0=\hbox{\includegraphics[width=\linewidth]{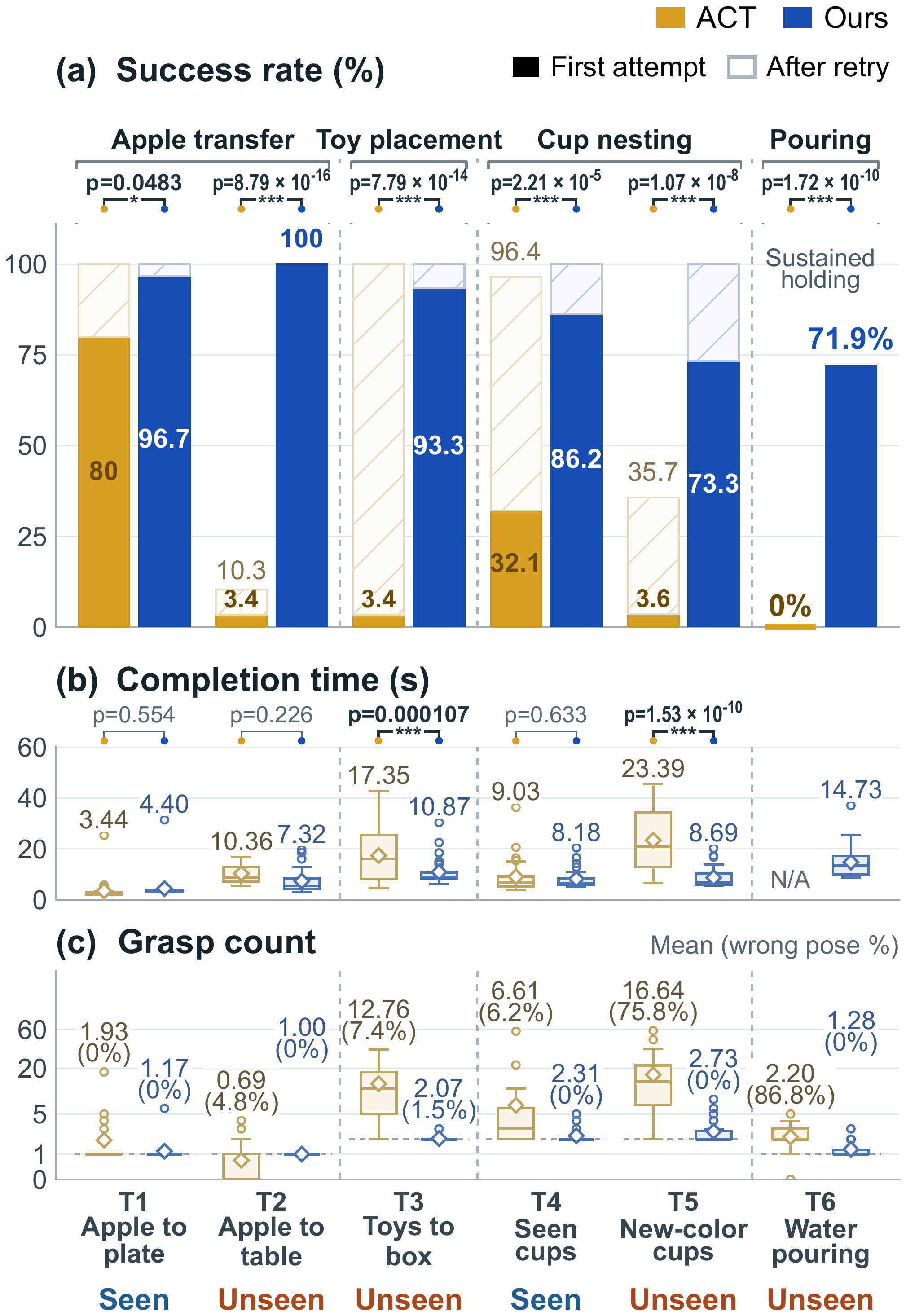}}%
\ifdim\ht0>1.495\linewidth
\leavevmode\vbox{\offinterlineskip%
  \hbox{\includegraphics[trim=0bp 193.20bp 0bp 0.00bp,clip,width=\linewidth]{Figure/figure6.png}}%
  \hbox{\includegraphics[trim=0bp 109.08bp 0bp 181.68bp,clip,width=\linewidth]{Figure/figure6.png}%
    \llap{\raisebox{0.21952\linewidth}[0pt][0pt]{\color{white}\rule{0.10951\linewidth}{0.02725\linewidth}}\kern0.03915\linewidth}}%
  \hbox{\includegraphics[trim=0bp 0.00bp 0bp 261.24bp,clip,width=\linewidth]{Figure/figure6.png}}%
}%
\else\leavevmode\box0\fi%
\endgroup
    \caption{ACT versus the proposed framework across six tasks. (a) First-attempt success (solid) and additional success after retries (hatched); T6 permits no retries. (b) Completion times for successful trials. (c) Grasp counts across all trials, labeled with means and wrong grasp pose rates (in parentheses). Brackets compare methods within each task for first-attempt success and completion time. $^{*}p<0.05$, $^{**}p<0.01$, $^{***}p<0.001$.}
    \label{fig:task_performance}
\end{figure}

Training demonstrations covered cup nesting and transferring an apple from a tabletop to a plate. We evaluated six tasks, illustrated in Fig.~\ref{fig:evaluation_tasks}. T1 and T4 used the training tasks and objects. T2 reversed the apple-transfer direction, T3 introduced a new object and task, and T5 changed the cup color.  T6 required participants to lift the cup with the prosthetic hand, maintain the grasp while water was poured from a large tumbler into it for 3--5s, and then place the cup back on the table and release it. The apple-transfer and pouring tasks (T1, T2, and T6) required one grasp--release cycle each, whereas toy placement and cup nesting (T3, T4, and T5) required two. Figure~\ref{fig:task_familiarity_alpha} shows the model-predicted familiarity scores for the six tasks, reflecting their estimated compatibility with the training-task patterns.

\subsection{Data and Model Configuration}
For semantic intent anticipation, we selected Qwen3-VL-4B~\cite{bai2025qwen3vl} for its support for visual-history processing and local deployment. We fine-tuned the model using LoRA~\cite{hu2021lora} on 110 demonstrations. Temperature scaling~\cite{guo2017calibration} on 37 separate calibration episodes yielded $T=4.143$.

For the temporal prior, the CT-HMM generator was estimated from command-state transitions and dwell times in the training demonstrations and remained fixed during inference.

Uncertainty estimator used a separate, frozen Qwen3-VL-4B. Context-aware release safety filtering used Gemini Robotics ER~2 Preview~\cite{google2026roboticser2}, selected for its robotics-oriented spatial reasoning capabilities.

\subsection{Compared Methods}
 Our imitation-learning baseline was Action Chunking with Transformers (ACT)~\cite{zhao2023act}, trained on our demonstration data. We compared the proposed framework with ACT and three VLM-based baselines, as summarized in Table~\ref{tab:compared_methods}. All VLM-based methods used Qwen3-VL-4B for semantic intent anticipation. The ablations examined the contributions of the temporal prior, uncertainty estimator, and context-aware release safety filtering.

\begin{table}[t]
\centering
\caption{Components used by the compared methods.}
\label{tab:compared_methods}
\footnotesize
\setlength{\tabcolsep}{2pt}
\renewcommand{\arraystretch}{1.18}
\begin{tabular*}{\linewidth}{@{\extracolsep{\fill}}lcccc@{}}
\toprule
Method & \shortstack{Temporal\\prior} & \shortstack{Uncertainty\\estimator} & \shortstack{Prior weight\\($\alpha$)} & \shortstack{Release\\filter} \\
\midrule
ACT & --- & --- & --- & --- \\
Pure VLM & --- & --- & --- & --- \\
Fixed $\alpha$ & $\checkmark$ & --- & Fixed & --- \\
Adaptive $\alpha$ & $\checkmark$ & $\checkmark$ & Adaptive & --- \\
Ours & $\checkmark$ & $\checkmark$ & Adaptive & $\checkmark$ \\
\bottomrule
\end{tabular*}
\end{table}

\begin{figure*}[!t]
    \centering
    \begingroup%
\setbox0=\hbox{\includegraphics[width=0.93\linewidth]{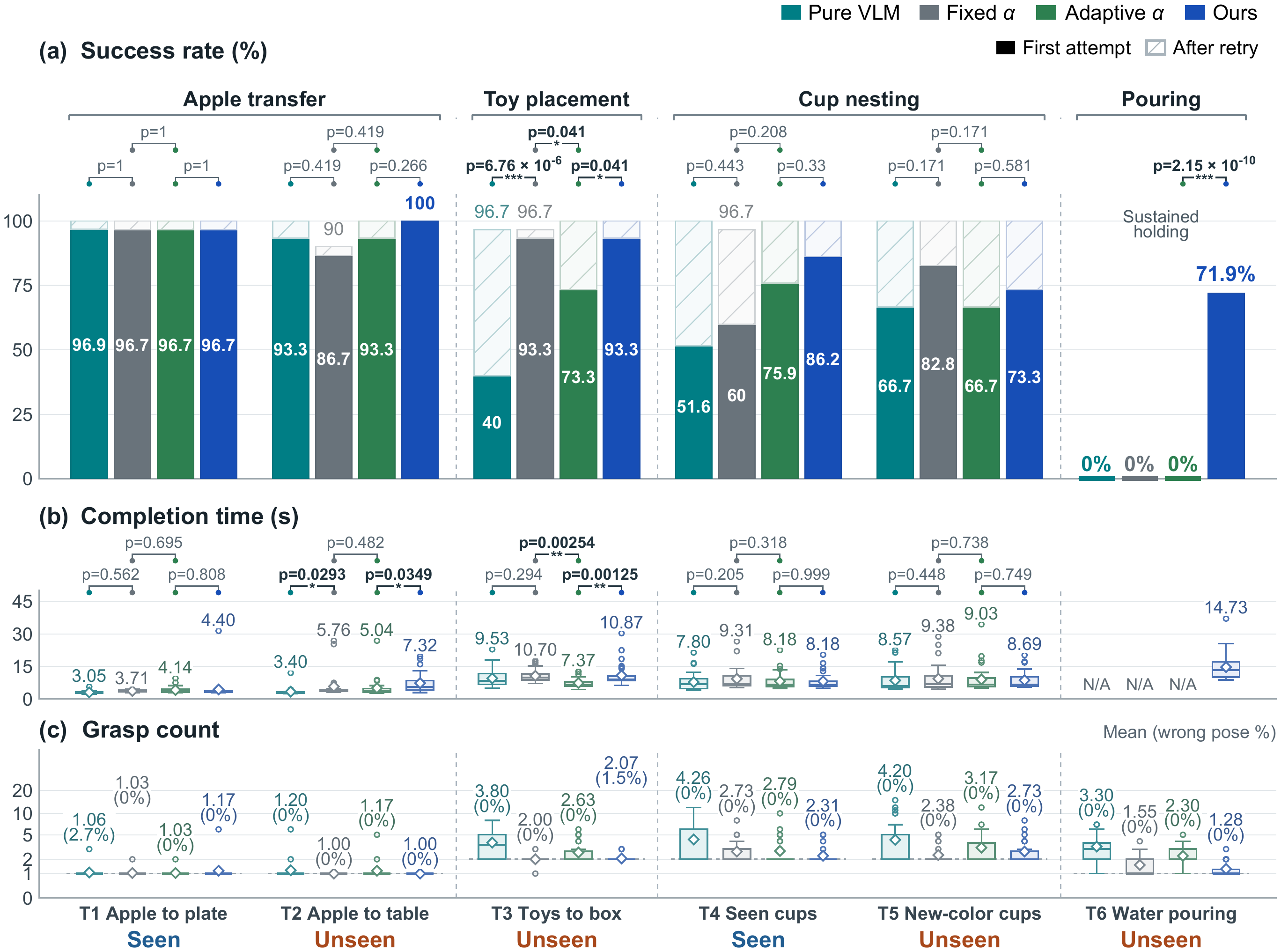}}%
\ifdim\ht0>.802\linewidth
\leavevmode\vbox{\offinterlineskip%
  \hbox{\includegraphics[trim=0bp 209.34bp 0bp 0.00bp,clip,width=\linewidth]{Figure/figure7.png}}%
  \hbox{\includegraphics[trim=0bp 110.70bp 0bp 198.54bp,clip,width=\linewidth]{Figure/figure7.png}%
    \llap{\raisebox{0.12537\linewidth}[0pt][0pt]{\color{white}\rule{0.05629\linewidth}{0.01462\linewidth}}\kern0.06506\linewidth}}%
  \hbox{\includegraphics[trim=0bp 0.00bp 0bp 292.32bp,clip,width=\linewidth]{Figure/figure7.png}}%
}%
\else\leavevmode\box0\fi%
\endgroup
    \caption{Comparison of four VLM-based configurations across T1–T6: (a) first-attempt success and additional success after retries; (b) completion times for successful trials; and (c) grasp counts, with wrong grasp pose rates in parentheses. T6 permits no retries. Brackets in (a) and (b) compare adjacent methods within each task. * $p<0.05$, ** $p<0.01$, *** $p<0.001$.}
    \label{fig:ablation_study}
\end{figure*}

\subsection{Evaluation Metrics}

\subsubsection{Overall Framework Evaluation}
We evaluate first-attempt success rate, final success rate, completion time, grasp count, and wrong grasp pose rate. First-attempt success requires completion without recovery attempts or redundant grasps before task completion, whereas final success allows retries. Completion time spans control activation to participant termination for successful trials. Grasp count records grasp episodes per trial. Wrong grasp pose rate is the proportion of B/C commands inconsistent with the required pose: B for T1/T2/T3 and C for T4/T5/T6. Grasp count and wrong grasp pose rate include successful and failed trials. For T6, only first-attempt success rate is reported, as any failed attempt constitutes trial failure with water spilling from cup.

\textit{Statistical analysis.} We used Firth logistic regression for first-attempt success and factorial ANOVA for completion time on successful trials to assess the effects of method, training exposure (seen vs. unseen), and their interaction. Within each task, we also compared ACT with Ours and adjacent ablation variants; no completion-time comparison was possible for T6 because only Ours succeeded.

\subsubsection{Uncertainty Estimator}
We evaluate how the familiarity weight $\alpha$ varies over a trial and whether the estimator activates the release filter as intended. We report the mean $\alpha$ and the 25th--75th percentiles across trials at each normalized time point. Release-filter activation accuracy measures how often the filter was activated or bypassed as expected for each task at candidate grasp-to-release transitions. The expected behavior was to bypass the filter on T1, T4, and T5 and activate it on T2, T3, and T6.

\subsubsection{Context-Aware Release Safety Filtering}
We evaluate release-review accuracy, which measures agreement between the filter's allow/block decisions and human annotations of whether release was appropriate at that moment.

\section{Results and analysis}
\label{sec:results}
In this section, we first compare our method with ACT and then assess the contribution of each module through ablation study. The supplementary video provides a detailed side-by-side comparison of the methods on each of the six tasks.
\subsection{Comparison with ACT}
\label{sec:task_performance_comparison}

Figure~\ref{fig:task_performance} compares ACT with our framework across six tasks. Task-averaged first-attempt success was higher for our framework than for ACT (86.9\% vs. 20.4\%; method effect, $p=7.76\times10^{-38}$). Across methods, first-attempt success was lower on unseen than on seen tasks (exposure effect, $p=0.00051$), but our framework's advantage over ACT was larger on unseen tasks (82.0 vs. 35.4 percentage points; interaction, $p=0.00045$). On T6 (pouring), which required sustained holding, our framework achieved 71.9\% first-attempt success, whereas ACT completed no trials. Completion time was therefore compared only for successful trials on T1--T5. Our framework was faster overall than ACT (adjusted means: 7.84 vs. 13.15~s; method effect, $p=1.47\times10^{-6}$), and unseen tasks took longer on average across methods (exposure effect, $p=9.87\times10^{-12}$). The time difference depended on exposure: our framework was 8.90~s faster than ACT on unseen tasks but 0.08~s slower on seen tasks (interaction, $p=1.04\times10^{-5}$).

On the unseen tasks, ACT exhibited partial but uneven generalization. On T3 (toy placement), ACT achieved 100\% final success but only 3.4\% first-attempt success, indicating that most trials required retries. The 100\% final success rate is because the task is similar as T1. On T5 (nesting cups of unfamiliar colors), repeated grasp attempts were accompanied by incorrect grasp-pose selections, suggesting that ACT's grasp selection was sensitive in object appearance.

T2 revealed a different failure pattern: ACT frequently failed to initiate a grasp when the apple was initially on the plate. Its low grasp count reflects unsuccessful action initiation rather than efficient execution. One possible explanation is that the apple-on-plate configuration resembles the terminal state of the familiar T1 task, leading ACT to reproduce completion-associated behavior rather than initiate the reversed transfer. This suggests difficulty distinguishing visually similar situations associated with different manipulation stages or goals.

T6 introduced a sustained-holding requirement: the receiving cup had to remain grasped throughout pouring. ACT did not complete the task in the operator-reported tests, whereas the proposed framework completed most trials. This contrast highlights the difficulty of transferring familiar grasp--release patterns to an unfamiliar holding phase.

\subsection{Ablation Study}
\label{sec:ablation_study}

Figure~\ref{fig:ablation_study} compares Pure VLM, Fixed $\alpha$, Adaptive $\alpha$, and our full framework across six tasks. Task-averaged first-attempt success differed among configurations (58.1\%, 69.9\%, 67.6\%, and 86.9\%, respectively; method effect, $p=2.28\times10^{-6}$) and was lower on unseen than on seen tasks (exposure effect, $p=7.39\times10^{-5}$). On T6 (pouring), the full framework achieved 71.9\% first-attempt success, whereas none of the three ablations succeeded. Completion time was therefore compared only for successful trials on T1--T5. Estimated mean completion times were 6.50, 7.78, 6.76, and 7.91~s, respectively (method effect, $p=0.00539$), with longer times on unseen tasks (exposure effect, $p=1.80\times10^{-7}$). There was no clear evidence that the differences among configurations varied between seen and unseen tasks for either first-attempt success (interaction, $p=0.209$) or completion time (interaction, $p=0.368$).

Pure VLM achieved 66.7\% first-attempt success across the three unseen non-pouring tasks, showing that it could generalize beyond the training tasks without a temporal prior. Adding the prior with fixed $\alpha$ made the clearest difference on T3 (toy placement), which required two grasp--release cycles: first-attempt success rose from 40.0\% to 93.3\% ($p<0.001$). The two cup-nesting tasks (T4 and T5) showed the same direction of change, yet neither difference was significant. This pattern suggests that temporal regularization can help when a task requires repeated, well-timed transitions. Its benefit was not uniform; on T2 (reversed apple transfer), the fixed prior prolonged successful trials by 2.43~s ($p=0.029$) without improving first-attempt success. This trade-off motivates adapting the prior's influence during interaction.

With Adaptive $\alpha$, all trials on T1--T5 ultimately succeeded. On T2 (reversed apple transfer), the final failure rate fell from 10.0\% with Fixed $\alpha$ to 0\% with Adaptive $\alpha$. Fixed $\alpha$ sometimes failed to complete the transfer because the controller issued a single grasp command but never initiated release. Across T1--T5, successful trials were 1.03~s shorter on average with Adaptive $\alpha$ than with Fixed $\alpha$ (6.76 vs. 7.78~s; $p=0.0366$). The largest reduction was on T3, where successful trials were 3.30~s shorter ($p=0.00254$), although first-attempt success fell from 93.3\% to 73.3\% ($p=0.041$). Neither configuration succeeded on T6, indicating that adapting the temporal prior alone was insufficient for pouring in these experiments.

Adding the context-aware release safety filter to Adaptive $\alpha$ produced the largest gain on T6 (pouring), where the receiving cup had to remain grasped throughout the pour. First-attempt success rose from 0\% with Adaptive $\alpha$ to 71.9\% with the full framework ($p=2.15\times10^{-10}$). Because Adaptive $\alpha$ never completed T6, the time cost could be compared only on T1--T5. Across these tasks, successful trials took an average of 1.15~s longer with the filter (7.91 vs. 6.76~s; $p=0.0184$). The increase was most apparent on T2 (2.35~s; $p=0.0349$) and T3 (3.50~s; $p=0.00125$), with no clear time difference on T1, T4, or T5.

\begin{table}[!t]
    \centering
    \caption{Release-filter activation accuracy (\%).}
    \label{tab:review_activation_accuracy}
    \begingroup
    \footnotesize
    \setlength{\tabcolsep}{3pt}
    \renewcommand{\arraystretch}{1.2}
    \begin{tabular*}{\columnwidth}{@{\extracolsep{\fill}}lrrrrrrr@{}}
        \hline
        \textbf{Task} & \textbf{T1} & \textbf{T2} & \textbf{T3} & \textbf{T4} & \textbf{T5} & \textbf{T6} & \textbf{Overall} \\
        \hline
        Accuracy & 97.1 & 59.6 & 100.0 & 93.2 & 93.9 & 93.9 & \textbf{91.8} \\
        \hline
    \end{tabular*}
    \par\smallskip

    \endgroup
\end{table}

\begin{figure}[!t]
    \centering
    \includegraphics[width=\linewidth]{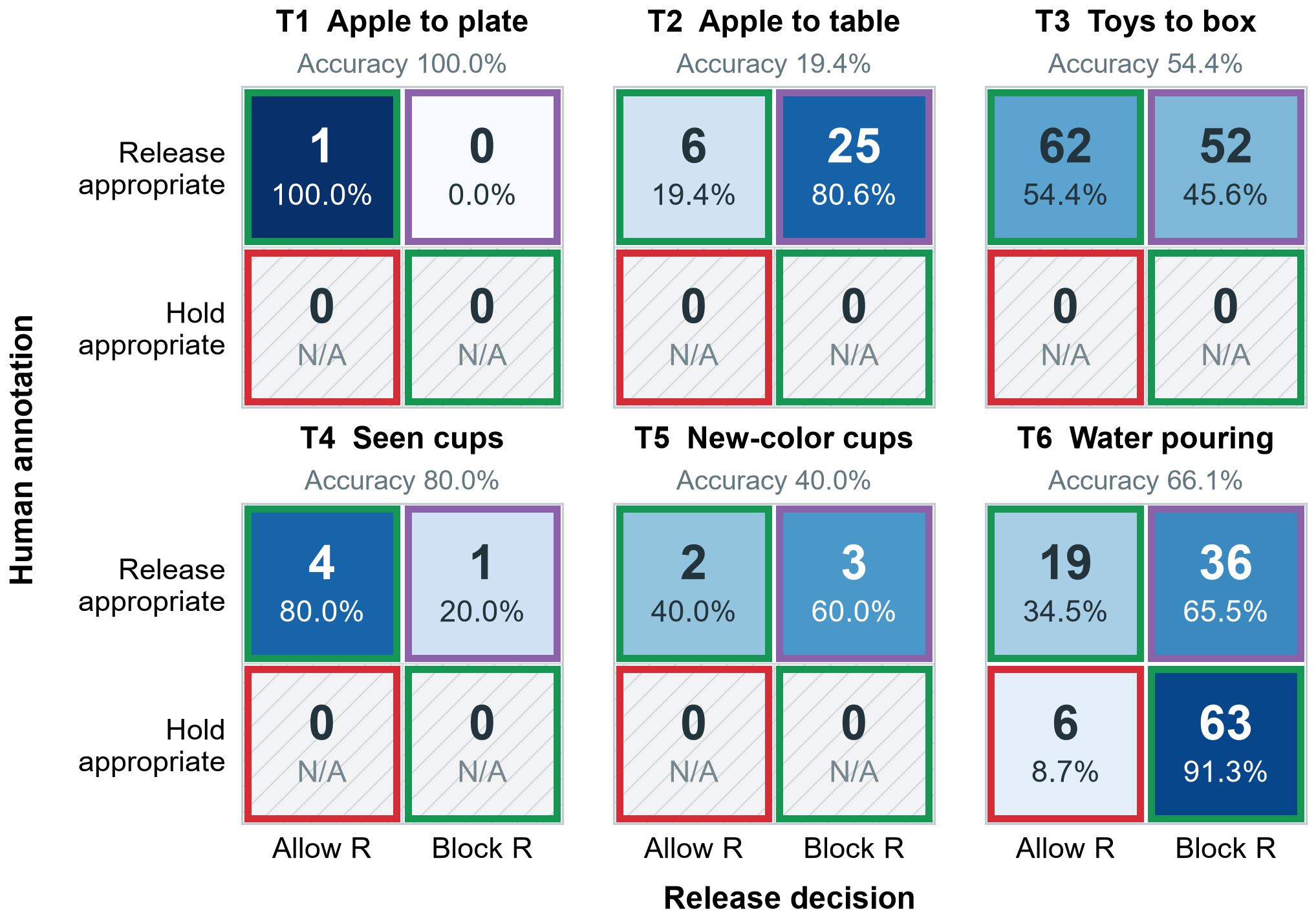}
    \caption{Release-review confusion matrices across T1-T6, restricted to candidates that entered the filter module. Rows indicate human-annotated release appropriateness, and columns indicate the filter's allow/block decisions. Cells show counts and row-normalized percentages. Green, purple, and red outlines denote correct decisions, unnecessary blocking, and risky release, respectively.}
    \label{fig:release_decision_confusion}
\end{figure}

\subsection{Uncertainty Estimator Analysis}
\label{sec:task_familiarity_analysis}

Figure~\ref{fig:task_familiarity_alpha} shows how the estimator weighted the learned temporal prior over the course of each task. The weight $\alpha$ remained generally high for both seen tasks (T1 and T4) and for cup nesting with unseen colors (T5), suggesting that a change in appearance alone did not make the interaction unfamiliar. By contrast, $\alpha$ was generally lower for toy placement (T3) and pouring (T6). Reversed apple transfer (T2) was less clearly distinguished: familiarity increased as the trial progressed, possibly because the two transfer directions share the same object and grasp.

Overall release-filter activation accuracy was 91.8\% (Table~\ref{tab:review_activation_accuracy}). Accuracy was lowest on T2 (59.6\%), consistent with the ambiguity between the two apple-transfer directions. On T6, the mean $\alpha$ remained below the review threshold of 0.95, but individual transitions did exceed it and bypass review.

\subsection{Context-Aware Release Safety Filtering}
\label{sec:release_decision_analysis}

Figure~\ref{fig:release_decision_confusion} compares the filter's decisions with human judgments of whether release was appropriate. The estimator generally assigned high familiarity to apple-to-plate transfer (T1) and both cup-nesting tasks (T4 and T5), so few release attempts on these tasks reached the filter. Across T1--T5, all reviewed attempts were annotated as appropriate to release. Errors consisted solely of blocking appropriate releases (purple outlines), which delay release. Most such blocks occurred during reversed apple transfer (T2) and toy placement (T3).

Pouring (T6) illustrates the trade-off between preventing early release and releasing the cup on time. When the receiving cup needed to remain held, the filter blocked 91.3\% of release attempts (63/69). It allowed the remaining six (red outline), creating a risk of an unintended drop. Conversely, when release was appropriate, the filter still blocked 65.5\% of attempts (36/55). Thus, during T6, the filter was more reliable at recognizing when to grasp and release the cup.

\section{Discussion}

Our framework achieved higher mean first-attempt success than both ACT and Pure VLM across the three unseen non-pouring tasks. On T1--T5, weighting the temporal prior according to estimated uncertainty shortened successful trials compared with using a fixed weight. During pouring, the release filter blocked most attempts to open the hand while the receiving cup still needed to be held, and first-attempt success rose from 0\% without the filter to 71.9\% with it.

Latency remains a practical limitation. Semantic intent anticipation and uncertainty estimator averaged 0.35s and 0.30s respectively, per request and ran in parallel. Local postprocessing, including the temporal prior and uncertainty-aware temporal regularization, averaged 0.69ms. Context-aware release safety filtering required an additional 1.23s on average when invoked. Mean image-to-decision latency was 0.37s without filter and 1.60s with filter.

Other limitations concern visual ambiguity and evaluation scope. Occlusion or similar observations associated with different intentions can lead to incorrect familiarity estimates or release assessments. Conservative release blocking can also delay appropriate actions. Moreover, evaluation with participants without motor impairments using an arm-guided prototype leaves performance in everyday prosthesis use unverified. Future work should examine broader users and environments, reduce review latency, and investigate additional sensing for ambiguous interactions.

\bibliographystyle{IEEEtran}
\bibliography{IEEEabrv,refs}

\end{document}